\documentclass{article}
\usepackage{spconf,amsmath,graphicx,hyperref}
\usepackage{graphicx} % 处理图片
\usepackage{booktabs} % 画表格线
\usepackage{multirow} % 允许合并单元格
\usepackage{pifont}   % 允许使用\ding{51}等符号
\usepackage{caption}
\usepackage{float}
\usepackage{stfloats}
\graphicspath{{figures/}}
\usepackage{times}
\usepackage{xcolor}
\usepackage{caption}
\usepackage{latexsym}
\usepackage{amsmath} 
\usepackage{multicol} 
\usepackage{enumitem}
\usepackage{xspace}
\usepackage{array}
\usepackage{subcaption}
\usepackage{svg}
\usepackage{pdflscape, amssymb, url, hyperref, enumitem, graphicx, mathtools}
\usepackage[table]{xcolor}
\AtBeginDocument{%
  }

\title{PATH: Policy Learning for Audio-Grounded Tool Use in Hop-Aware Agentic Retrieval-Augmented Spoken Question Answering}

\name{\shortstack[c]{
Yuwen Wang$^{1}$, Tian-hao Zhang$^{1}$, Ziyang Jiang$^{1}$,
Yilin Ren$^{1}$, Xueyan Chen$^{1}$, \\
Qingyu Pan$^{2}$, Chen Feng$^{3}$, Xinyuan Qian$^{1}$
}}
\address{
    $^{1}$ University of Science and Technology Beijing, China
    $^{2}$ Zhengzhou University, China\\
    $^{3}$ Queen's University Belfast, United Kingdom
}

\begin{document}
%\ninept
%
\maketitle

\begin{abstract}
Existing spoken question answering (SQA) benchmarks are largely closed-book, with answers available from speech alone.
Yet real-world questions often require external and potentially time-varying knowledge.
To answer such questions, a Large Audio-Language Model (LALM) must identify spoken clues, decide whether to search, formulate a query and reason over retrieved evidence.
We define this setting as agentic retrieval-augmented SQA (RagSQA).
To learn this policy, we introduce RagSQA-Corpus, containing 11,332 audio-grounded tool-use trajectories over 38.68 hours of audio.
Building on this corpus, we propose a \textbf{P}olicy learning framework for \textbf{A}udio-grounded \textbf{T}ool use with adaptive retrieval \textbf{H}ops (PATH).
We introduce RagSQA-Bench for live web-rollout evaluation with 1,189 held-out samples spanning Direct Answer, Single Retrieval and Multiple Retrieval questions.
Under live web rollouts, PATH improves overall F1 by 38.4 points over direct answering and by 40.2 points over an agent harness with the same Qwen2-Audio backbone.
PATH turns web search from a callable tool into an audio-grounded retrieval policy for SQA.
Data and code will be released.
\end{abstract}

\begin{keywords}
SQA, RAG, LALM, RagSQA, PATH
\end{keywords}

\section{Introduction}

Spoken Question Answering (SQA) extends question answering to spoken inputs, requiring models to understand and reason over speech rather than text alone.
Despite recent progress, most SQA settings remain closed-book, where the answer is assumed to be contained in the spoken content.
This assumption overlooks common situations in which speech provides an entity, event or contextual clue, while answering requires external and possibly changing knowledge.
A capable model must therefore determine whether retrieval is needed, formulate a query from spoken clues and reason over retrieved evidence.

\begin{figure}
    \centering
    \includegraphics[width=0.5\textwidth,keepaspectratio]{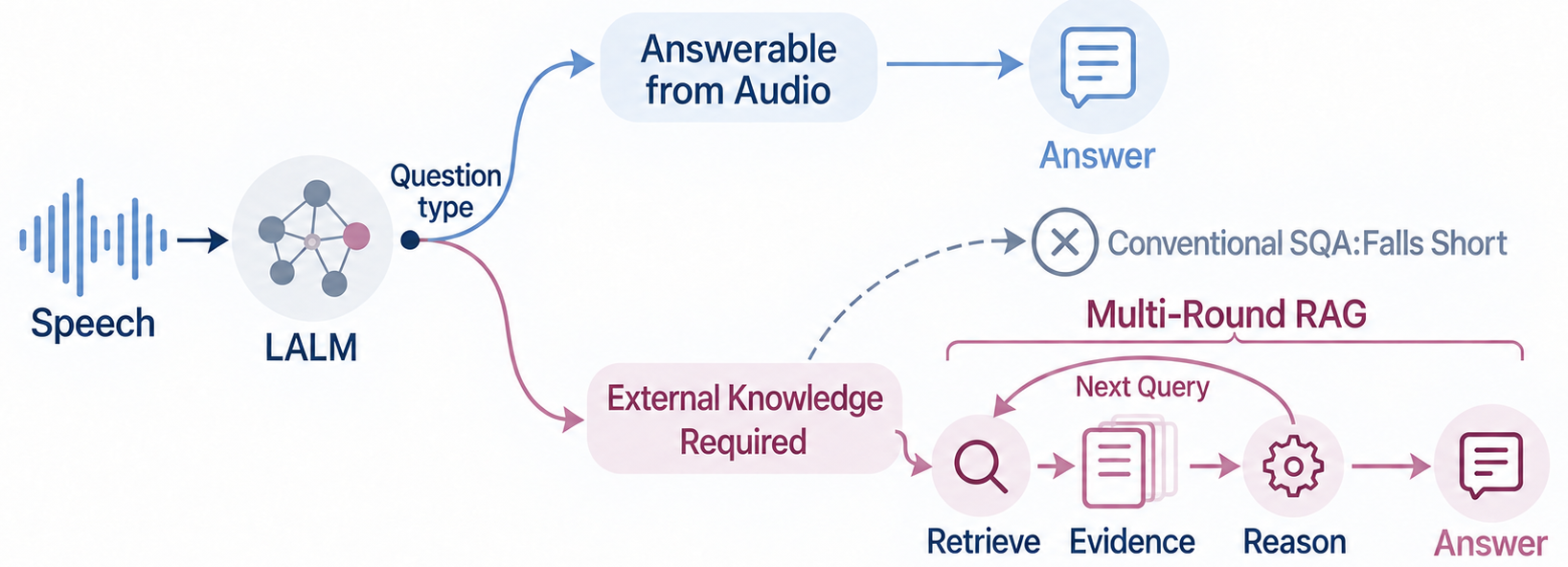}
    \caption{The RagSQA task. Given a spoken passage and question, the model either answers directly or iteratively searches the web before answering.}
    \label{fig:task_example}
\end{figure}

Prior work improves SQA through robust speech-text modeling and end-to-end audio understanding~\cite{speechbert,dual,mrd-net,speechdpr,librisqa}.
To incorporate external information, recent speech RAG systems retrieve audio segments or textual knowledge from spoken inputs~\cite{wavrag,voxrag,enhancing}.
Text RAG can learn when to retrieve~\cite{selfrag}, but does not reason over speech.
Planning-based multimodal systems retrieve temporal spans or modalities from indexed audiovisual collections~\cite{planrag,omnirag}, while SpeechAgent-R coordinates task-specific audio skills~\cite{hiu}.
However, these systems rely on indexed collections or task-specific tools rather than open-web retrieval from speech.

To address this gap, we define agentic retrieval-augmented spoken question answering (RagSQA).
Given a spoken passage and a question, the model must decide whether to answer directly or invoke web search.
After observing retrieved evidence, it may answer or issue a follow-up query.
We study RagSQA under three retrieval settings: Direct Answer (DA), Single Retrieval (SR) and Multiple Retrieval (MR).
To make this policy learnable, we construct RagSQA-Corpus, a collection of audio-grounded retrieval trajectories for training.
It supervises retrieval decisions, search actions, evidence-conditioned reasoning and final answers.

Building on RagSQA-Corpus, we propose PATH, a framework for audio-grounded tool use.
Rather than treating retrieval as externally supplied context, PATH learns an audio-grounded policy for agentic web search.
To evaluate PATH under real web rollouts, we construct RagSQA-Bench, which measures both answer quality and retrieval behavior.
Experiments show that existing LALMs and cascaded ASR--LLM systems struggle on RagSQA.
Simply providing tool access does not yield effective search behavior.
PATH substantially improves both retrieval decisions and answer accuracy.
It raises overall F1 from 17.6 to 56.0, with the largest gain on MR questions.
Our contributions are as follows:
\begin{itemize}[noitemsep,topsep=2pt,leftmargin=*] 
    \item We formulate \textit{RagSQA}, an agentic retrieval-augmented SQA task requiring audio-grounded search decisions.
    \item We construct \textit{RagSQA-Corpus} and propose \textit{PATH}, which learns adaptive web search behavior from audio-grounded retrieval trajectories.
    \item We introduce \textit{RagSQA-Bench} for real web rollout evaluation of answer quality and retrieval behavior across DA, SR, and MR questions.
\end{itemize}
\section{Method}
\begin{figure*}[t]
    \centering
    \includegraphics[
        width=\textwidth
    ]{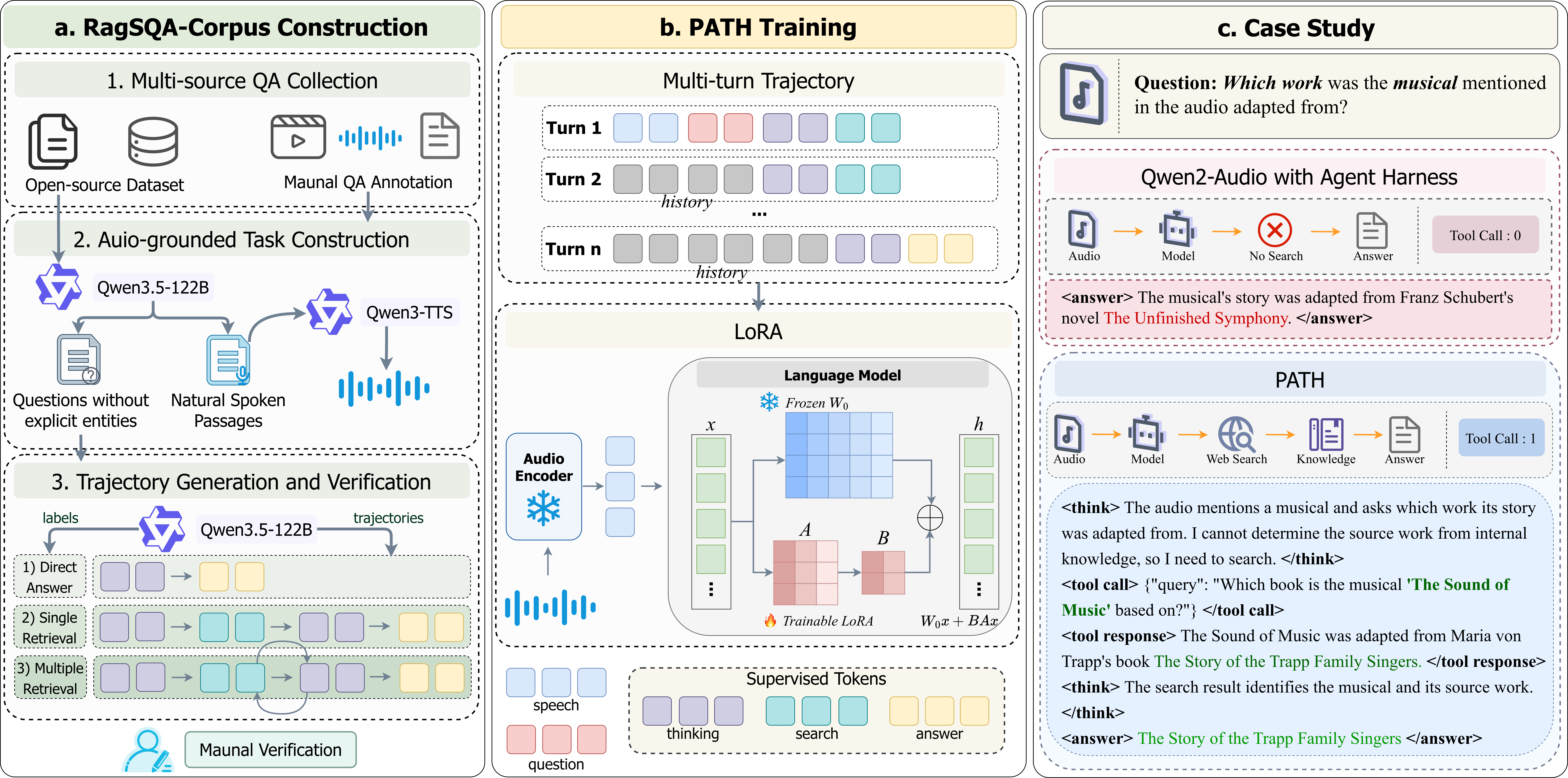}
    \caption{a) RagSQA-Corpus construction from public QA sources and annotated real speech. b) PATH training on multi turn retrieval trajectories with a frozen audio encoder and LoRA adapted language model. c) A real rollout where the base model does not search, while PATH retrieves evidence and answers correctly.}
    \label{fig:figure2}
\end{figure*}
\subsection{Problem Definition}

A capable LALM for SQA should go beyond answering from speech alone. 
It should determine when RAG is needed, ground search queries in what it hears and use retrieved evidence to guide subsequent actions. 
We formulate this task as RagSQA. 
Given a spoken input \(u\) and question \(q\), the LALM generates a final answer \(y\), optionally through a sequence of search queries.
The resulting interaction trajectory is represented as:
\[
\hat{\tau}(u,q)=\big((s_i,e_i)_{i=1}^{K},y\big),
\qquad e_i=R(s_i).
\]
Here, \(s_i\) is the query at retrieval step \(i\), and \(e_i\) is the evidence returned by the search tool \(R(\cdot)\).
\(K\) is the number of retrieval steps and may be zero.
When \(K=0\), the LALM answers directly from \(u\) and \(q\).
When \(K>0\), it uses spoken clues and retrieved evidence to form subsequent queries and produce \(y\).
RagSQA therefore evaluates whether a LALM can turn spoken clues into adaptive RAG actions and use external knowledge to answer spoken questions.

\subsection{RagSQA-Corpus Construction}

To develop this capability, we argue that a high quality training corpus should 1) require LALMs to ground spoken clues and integrate external knowledge, 2) provide verifiable retrieval decisions and search evidence, and 3) cover decision paths ranging from direct answering to multi step retrieval. 
Guided by these principles, we construct RagSQA-Corpus from complementary data sources, as shown in Fig.~\ref{fig:figure2}(a).

We first collect QA pairs and supporting external knowledge from public datasets~\cite{librisqa,hotpotqa,wikiqa}.
We also select real speech clips from public videos and manually annotate QA pairs.
To ensure that retrieval is driven by speech, Qwen3.5-122B~\cite{qwen3} replaces explicit entities in questions from the public datasets with referential descriptions and generates natural spoken passages containing clues about key entities.
Qwen3-TTS~\cite{qwen3tts} synthesizes these passages in multiple voices.

Next, Qwen3.5-122B assigns each QA pair a required retrieval depth and generates its trajectory.
This yields Direct Answer (DA), Single Retrieval (SR) and Multiple Retrieval (MR) samples with 0, 1 and 2 web searches.
For DA samples, it generates the reasoning process directly.
For SR and MR samples, it uses source-provided evidence and answers to generate reasoning and independently searchable golden queries without unresolved references.
Each trajectory contains reasoning and a final answer, with search queries and retrieved evidence for SR and MR samples.
Manual review resolves incomplete queries, answer leakage and trajectory inconsistencies, and removes samples with unavailable audio.
After review, RagSQA-Corpus contains 11,332 samples spanning 38.68 hours, including 2,999 zero-hop, 2,997 one-hop and 5,336 two-hop samples, with 52.9\% real speech, 47.1\% TTS, 13.2\% Chinese and 86.8\% English samples.

\textbf{PATH Training.}
PATH is initialized from Qwen2-Audio-7B-Instruct and trained on the verified trajectories from RagSQA-Corpus using LoRA SFT. 
The training objective enables the model to learn structured decision making and tool use behavior from complete interaction trajectories. 
LoRA adapts the language model by supervising generated reasoning, web search calls and answer tokens, while the audio encoder remains frozen, as shown in Fig.~\ref{fig:figure2}(b).

\begin{table*}[t]
\centering
\caption{Performance on RagSQA-Bench.
F1, BS, and \(\bar{S}\) denote token level F1 (\%), BERTScore (\%) and average search actions.
\textbf{Bold} and \underline{underlining} mark the best and second best F1 and BS, and -- denotes not applicable.}
\label{tab:main_results}
\resizebox{\textwidth}{!}{%
\begin{tabular}{lcccccccccccc}
\toprule
& \multicolumn{3}{c}{DA} & \multicolumn{3}{c}{SR} & \multicolumn{3}{c}{MR} & \multicolumn{3}{c}{All} \\
\cmidrule(lr){2-4} \cmidrule(lr){5-7} \cmidrule(lr){8-10} \cmidrule(lr){11-13}
\textbf{Model}
& \textbf{F1} & \textbf{BS} & \(\mathbf{\bar{S}}\)
& \textbf{F1} & \textbf{BS} & \(\mathbf{\bar{S}}\)
& \textbf{F1} & \textbf{BS} & \(\mathbf{\bar{S}}\)
& \textbf{F1} & \textbf{BS} & \(\mathbf{\bar{S}}\) \\
\midrule

\rowcolor{gray!15}
\multicolumn{13}{c}{\textbf{\textit{(a) Direct Answer}}} \\
\midrule
Kimi-Audio
& 41.3 & 70.68 & -- & 27.9 & 61.96 & -- & 42.0 & 70.50 & -- & 38.2 & \underline{68.39} & -- \\
Qwen2-Audio
& 31.1 & 63.88 & -- & 8.1 & 46.36 & -- & 13.8 & 51.77 & -- & 17.6 & 54.06 & -- \\
MidasHengLM
& 38.4 & 66.72 & -- & 18.6 & 55.97 & -- & 35.2 & 62.82 & -- & 32.0 & 62.26 & -- \\
Qwen3-ASR + Qwen3.5-9B
& \underline{43.2} & \underline{69.69} & -- & 29.0 & 63.38 & -- & 43.4 & 66.48 & -- & 39.7 & 66.67 & -- \\
Qwen3-ASR + LLaMA-3.1-8B
& 31.4 & 63.62 & -- & 17.1 & 50.85 & -- & 35.7 & 59.72 & -- & 29.7 & 58.65 & -- \\
FireRedASR + Qwen3.5-9B
& 40.5 & 67.81 & -- & 24.4 & 56.88 & -- & 40.5 & 64.78 & -- & 36.4 & 63.69 & -- \\
FireRedASR + LLaMA-3.1-8B
& 30.3 & 62.94 & -- & 12.5 & 45.32 & -- & 35.5 & 59.21 & -- & 28.1 & 56.82 & -- \\
\midrule

\rowcolor{gray!15}
\multicolumn{13}{c}{\textbf{\textit{(b) With Agent Harness}}} \\
\midrule
Kimi-Audio
& 30.7 & 66.65 & 0.73 & 19.8 & 53.86 & 0.93 & 22.7 & 52.20 & 0.93 & 24.0 & 56.25 & 0.88 \\
Qwen2-Audio
& 34.7 & 66.83 & 0.00 & 7.2 & 44.92 & 0.00 & 10.6 & 47.05 & 0.00 & 15.8 & 51.49 & 0.00 \\
MidasHengLM
& 34.1 & 67.62 & 0.05 & 9.0 & 45.88 & 0.12 & 14.1 & 49.14 & 0.10 & 17.8 & 52.96 & 0.09 \\
\midrule

\rowcolor{gray!15}
\multicolumn{13}{c}{\textbf{\textit{(c) Retrieval-Required Inference}}} \\
\midrule
Kimi-Audio
& -- & -- & -- & 30.1 & 62.42 & 0.59 & 48.0 & 70.60 & 0.91 & \underline{41.5} & 67.63 & 0.79 \\
Qwen2-Audio
& -- & -- & -- & 11.1 & 46.42 & 1.00 & 12.4 & 44.04 & 1.00 & 11.9 & 44.89 & 1.00 \\
MidasHengLM
& -- & -- & -- & 22.5 & 58.50 & 0.55 & 45.5 & 68.46 & 1.19 & 37.2 & 64.84 & 0.96 \\
\midrule

\textit{\textbf{PATH(ours)}}
& \textbf{56.4} & \textbf{83.14} & 0.40 & \underline{34.7} & \underline{68.40} & 1.15 & \underline{66.6} & \underline{82.75} & 1.96 & \textbf{56.0} & \textbf{79.22} & 1.36 \\

\textit{\textbf{PATH(ours) + Gold Evidence}}
& -- & -- & -- & \textbf{58.4} & \textbf{82.57} & 1.00 & \textbf{84.7} & \textbf{91.75} & 2.00 & -- & -- & 1.25 \\
\bottomrule
\end{tabular}%
}
\end{table*}

\subsection{RagSQA-Bench Construction}

RagSQA-Bench follows the same construction protocol as RagSQA-Corpus, with source instances, audio clips and key entities disjoint from the training corpus.
It contains 1,189 samples and 3.77 hours of audio, including 299 DA, 301 SR and 589 MR samples, with 600 real-speech samples (50.5\%), 589 TTS samples (49.5\%), 16.8\% Chinese and 83.2\% English samples.
SR consists of QA pairs manually annotated for real speech clips selected from public videos.
MR combines 294 instances from HotpotQA and 295 instances from 2WikiMultihopQA.
These settings differ in data source and acoustic conditions, rather than forming a matched difficulty scale.
During evaluation, LALMs must generate queries and obtain evidence through real web search rollouts rather than receiving gold evidence.
RagSQA-Bench evaluates both answer accuracy and audio-grounded retrieval decisions.

\section{Experiments}

\subsection{Experimental Setup}

The LALM baselines are MiDashengLM-7B~\cite{MiDashengLM}, Kimi-Audio-7B-Instruct~\cite{Kimi-Audio} and Qwen2-Audio-7B-Instruct~\cite{Qwen2-Audio}.
Four cascaded baselines combine Qwen3-ASR~\cite{qwen3asr} or FireRedLLM~\cite{fireredasr} with Qwen3.5-9B or LLaMA-3.1-8B~\cite{llama31}.
For PATH, training uses rank 64, alpha 128, two epochs and a learning rate of \(3\times10^{-4}\) on a single NVIDIA A100 GPU.
Web search is conducted through Aliyun Cloud, and the top 5 results are used as evidence for each query.

Experiments cover DA, SR and MR groups of RagSQA-Bench under three inference settings.
Direct Answer evaluates models' ability to answer from speech alone.
Agent Harness provides tool instructions and web search access, while leaving the retrieval decision to the model.
Retrieval-Required Inference is applied to SR and MR and requires models to issue at least one web search query.
After each search, models can reason over the returned evidence and issue additional queries before answering.
Both retrieval settings use the same Agent Harness as PATH.
We evaluate PATH + Gold Evidence, which provides the complete and correct external knowledge required for SR and MR questions.
We report token-level F1~\cite{f1}, BERTScore (BS) and average search actions per sample, namely \(\bar{S}\).

\subsection{Main Results}

Table~\ref{tab:main_results}(a) shows that \textbf{Direct Answer} is insufficient for RagSQA-Bench: all baselines score below 40.0 F1 overall, and the strongest LALM and cascaded pipeline are nearly tied at 38.2 and 39.7. 
Because SR is constructed from real public video clips, natural speech and background noise make precise entity grounding more difficult than in MR, which uses clean synthesized speech.
The lower SR scores show that real speech makes spoken entity grounding harder, leaving subsequent search unable to recover the correct answer.
RagSQA-Bench therefore tests retrieval from realistic audio rather than clean synthesized speech alone.

With \textbf{Agent Harness}, LALMs still fail to use web search effectively (Table~\ref{tab:main_results}(b)).
Kimi-Audio drops from 38.2 to 24.0 F1, while Qwen2-Audio never invokes web search and MiDashengLM averages only 0.09 search actions.
A search interface alone does not teach a LALM when to retrieve or how to turn spoken clues into grounded queries.
\textbf{Retrieval-Required Inference} (Table~\ref{tab:main_results}(c)) forces at least one web search and improves SR and MR performance for all three LALMs.
Its effect differs across models.
On MR, Kimi-Audio rises from 22.7 to 48.0 F1 with nearly unchanged search actions of 0.93 and 0.91, while retrieval quality depends on more than search frequency.
By contrast, Qwen2-Audio rises only from 10.6 to 12.4 despite making one search action, showing that forced tool use alone is insufficient.
Solving RagSQA requires a policy that grounds search queries in speech and uses retrieved evidence to guide further retrieval and answer generation.

\textbf{PATH} learns the missing retrieval policy from complete trajectories.
On the same Qwen2-Audio backbone and Agent Harness, overall F1 rises from 15.8 to 56.0.
Its search behavior adapts to retrieval depth, increasing from 0.40 actions on DA to 1.15 on SR and 1.96 on MR, rather than omitting retrieval or following a fixed search pattern.
The advantage is clearest on MR: PATH reaches 66.6 F1 with 1.96 search actions, while Qwen2-Audio with Retrieval-Required Inference reaches only 12.4 F1 with 1.00 action.
This gap reflects PATH's ability to turn spoken clues into queries and retrieved evidence into further reasoning.

\subsection{Further Analysis}

\noindent\textbf{Gold Evidence }isolates the retrieval stage by replacing real rollout evidence with the complete relevant knowledge associated with a fully correct golden query.
Under this condition, F1 rises from 34.7 to 58.4 on SR and from 66.6 to 84.7 on MR. 
PATH can answer effectively when the query and retrieved knowledge are both correct. 
The remaining gap quantifies the loss from generating queries from speech and retrieving evidence through real web search.

\noindent\textbf{Search Behavior and Efficiency.} 
From SR to MR, PATH adds 0.81 search actions, increasing from 1.15 to 1.96. 
Rather than using a fixed number of searches, PATH increases its search depth when another piece of evidence is required. 
On DA, it still averages 0.40 actions, reflecting conservative verification when speech alone is uncertain and leaving room for tighter calibration. 
The additional steps have a moderate time cost, with median inference time rising from 1.3 seconds on DA to 2.1 seconds on SR and 2.9 seconds on MR. 
Gold Evidence avoids search API calls but takes 3.9, 9.9 and 17.0 seconds, so long evidence contexts remain costly and it serves as an accuracy reference rather than a latency target.

\noindent\textbf{Case Study.}
Fig.~\ref{fig:figure2}(c) compares Qwen2-Audio with and without PATH trajectory supervision under the same Agent Harness.
The base model makes no search call and returns the unsupported answer, whereas PATH retrieves the correct source work in one step.  
% The contrast comes from PATH's retrieval policy.  
% It recognizes when audio alone cannot support an answer and uses spoken clues to build a verifiable external evidence chain instead of relying on an unsupported internal guess.
The contrast captures the policy learned through trajectory supervision.
PATH recognizes that the spoken clue cannot justify an answer, resolves it into a searchable query, and grounds its response in a verifiable external evidence chain rather than an unsupported internal guess.
\section{Conclusion}

In this paper, we present RagSQA, a spoken question answering task that requires LALMs to ground spoken clues, decide when external knowledge is needed, generate web search queries and reason over returned evidence.
To make this capability learnable, we construct RagSQA-Corpus and train PATH through trajectory SFT to learn retrieval decisions and evidence conditioned answering.
We further present RagSQA-Bench to evaluate these abilities through real web rollouts across Direct Answer, Single Retrieval and Multiple Retrieval questions.
PATH reaches 56.0 overall F1, improving the same Qwen2-Audio backbone by 38.4 points over Direct Answer and 40.2 points over Agent Harness.
Its search actions rise from 0.40 on DA to 1.15 on SR and 1.96 on MR as retrieval needs increase, while Gold Evidence identifies precise query generation and reliable web retrieval as the main remaining challenges.
Together, RagSQA-Corpus, RagSQA-Bench and PATH provide a foundation for LALMs that turn spoken clues into grounded RAG actions.

% \begin{figure}[htb]

% \begin{minipage}[b]{1.0\linewidth}
%   \centering
%   \centerline{\includegraphics[width=8.5cm]{image1}}
% %  \vspace{2.0cm}
%   \centerline{(a) Result 1}\medskip
% \end{minipage}
% %
% \begin{minipage}[b]{.48\linewidth}
%   \centering
%   \centerline{\includegraphics[width=4.0cm]{image3}}
% %  \vspace{1.5cm}
%   \centerline{(b) Results 3}\medskip
% \end{minipage}
% \hfill
% \begin{minipage}[b]{0.48\linewidth}
%   \centering
%   \centerline{\includegraphics[width=4.0cm]{image4}}
% %  \vspace{1.5cm}
%   \centerline{(c) Result 4}\medskip
% \end{minipage}
% %
% \caption{Example of placing a figure with experimental results.}
% \label{fig:res}
% %
% \end{figure}

\bibliographystyle{IEEEbib}
\bibliography{refs}

\nocite{*}
\end{document}